\documentclass[conference]{IEEEtran}

\usepackage{cite}
\usepackage{amsmath,amssymb,amsfonts}
\usepackage{bm}
\usepackage{graphicx}
\usepackage{booktabs}
\usepackage{algorithm}
\usepackage{algorithmic}
\usepackage{xcolor}
\usepackage{tikz}
\usetikzlibrary{arrows.meta,calc,decorations.pathreplacing}
\usepackage{url}
\usepackage[hidelinks]{hyperref}

\newcommand{\NumChronoGateRate}{$26.5\%$}

\newcommand{\NumChronoGateVsScaffoldLosses}{11}
\newcommand{\NumChronoGateVsScaffoldMedian}{$-1.6\%$}
\newcommand{\NumChronoGateVsScaffoldP}{$9.8\times10^{-4}$}
\newcommand{\NumChronoGateVsScaffoldWins}{0}

\newcommand{\NumChronoN}{11}
\newcommand{\NumChronoPrimaryLosses}{11}
\newcommand{\NumChronoPrimaryMedian}{$-76.9\%$}
\newcommand{\NumChronoPrimaryP}{$9.8\times10^{-4}$}

\newcommand{\NumChronoPrimaryWorst}{$-153.6\%$}
\newcommand{\NumChronoPrimaryWorstSession}{2012-11-17}

\newcommand{\NumChronoScaffoldMean}{9.80}

\newcommand{\NumChronoTrainN}{16}
\newcommand{\NumChronoUdeMean}{17.55}
\newcommand{\NumCovBonferroni}{$1.9\times10^{-3}$}
\newcommand{\NumCovChronoBelowBonferroni}{0}
\newcommand{\NumCovChronoGateCondTopName}{NCLT's snow label}
\newcommand{\NumCovChronoGateCondTopP}{$5.1\times10^{-3}$}
\newcommand{\NumCovChronoGateCondTopRho}{$+0.77$}

\newcommand{\NumCovChronoMinP}{$5.1\times10^{-3}$}
\newcommand{\NumCovChronoUdeCondMaxRho}{0.26}
\newcommand{\NumCovChronoUdeCondMinP}{$0.44$}

\newcommand{\NumCovLosoBelowBonferroni}{0}
\newcommand{\NumCovLosoGateCondTopName}{mean ground-truth speed}
\newcommand{\NumCovLosoGateCondTopP}{$3.6\times10^{-3}$}
\newcommand{\NumCovLosoGateCondTopRho}{$+0.54$}
\newcommand{\NumCovLosoGateFilterTopName}{the UDE's Mahalanobis distance}
\newcommand{\NumCovLosoGateFilterTopP}{$2.6\times10^{-3}$}
\newcommand{\NumCovLosoGateFilterTopRho}{$+0.56$}
\newcommand{\NumCovLosoMinP}{$2.6\times10^{-3}$}
\newcommand{\NumCovLosoUdeCondMaxRho}{0.31}
\newcommand{\NumCovLosoUdeCondMinP}{$0.12$}
\newcommand{\NumCovLosoUdeFilterTopName}{the UDE's Mahalanobis distance}
\newcommand{\NumCovLosoUdeFilterTopP}{$4.7\times10^{-3}$}
\newcommand{\NumCovLosoUdeFilterTopRho}{$+0.53$}
\newcommand{\NumCovTests}{26}
\newcommand{\NumFsBlowupExponent}{16}
\newcommand{\NumFsBlowups}{14}
\newcommand{\NumFsGateDiverged}{1}
\newcommand{\NumFsN}{27}
\newcommand{\NumFsWorseThanUde}{26}
\newcommand{\NumGateThreshold}{24.7}
\newcommand{\NumHeadHeadingChrono}{$+49.9\%$}

\newcommand{\NumHeadHeadingLoso}{$+33.7\%$}
\newcommand{\NumHeadHeadingLosoLongest}{$+29.1\%$}
\newcommand{\NumHeadHeadingLosoP}{$4.5\times10^{-8}$}
\newcommand{\NumHeadHeadingLosoWins}{26}
\newcommand{\NumHeadSpeedChrono}{$+5.6\%$}

\newcommand{\NumHeadSpeedLoso}{$+3.8\%$}
\newcommand{\NumHeadSpeedLosoLongest}{$+0.2\%$}
\newcommand{\NumHeadSpeedLosoP}{$2.2\times10^{-5}$}

\newcommand{\NumLosoGateMean}{7.93}
\newcommand{\NumLosoGateRate}{$25.3\%$}
\newcommand{\NumLosoGateRateMax}{$31.0\%$}
\newcommand{\NumLosoGateRateMin}{$22.4\%$}

\newcommand{\NumLosoGateVsScaffoldMedian}{$-0.2\%$}
\newcommand{\NumLosoGateVsScaffoldP}{$0.077$}

\newcommand{\NumLosoGateVsScaffoldWorst}{$-2.0\%$}

\newcommand{\NumLosoGateVsUdeMedian}{$+32.2\%$}

\newcommand{\NumLosoGateVsUdeWins}{27}

\newcommand{\NumLosoN}{27}
\newcommand{\NumLosoPrimaryLosses}{27}
\newcommand{\NumLosoPrimaryMedian}{$-47.6\%$}
\newcommand{\NumLosoPrimaryMedianOnChronoScored}{$-56.4\%$}
\newcommand{\NumLosoPrimaryP}{$1.5\times10^{-8}$}

\newcommand{\NumLosoPrimaryWorst}{$-136.7\%$}
\newcommand{\NumLosoPrimaryWorstSession}{2012-11-17}
\newcommand{\NumLosoQv}{0.001}
\newcommand{\NumLosoScaffoldMean}{7.90}

\newcommand{\NumLosoScaffoldVsBaselineMedian}{$-0.1\%$}
\newcommand{\NumLosoScaffoldVsBaselineP}{$0.50$}

\newcommand{\NumLosoScaffoldVsBaselineWorst}{$-2.8\%$}

\newcommand{\NumLosoTau}{0.125}
\newcommand{\NumLosoTauFolds}{27}

\newcommand{\NumLosoTrainN}{26}
\newcommand{\NumLosoUdeMean}{12.20}
\newcommand{\NumOutageLongest}{120}

\newcommand{\NumResChronoMean}{$+1.18$}

\newcommand{\NumResLosoAbs}{3.40}
\newcommand{\NumResLosoGateAbs}{0.35}
\newcommand{\NumResLosoMean}{$-2.15$}
\newcommand{\NumResLosoRhoSpeed}{$-0.58$}
\newcommand{\NumResLosoRhoTurn}{$-0.03$}
\newcommand{\NumScaffoldGateRateChrono}{$9.0\%$}
\newcommand{\NumScaffoldGateRateLoso}{$8.0\%$}
\newcommand{\NumSnowSessions}{6}

\newcommand{\NumSynMedian}{$+5.8\%$}
\newcommand{\NumSynN}{27}

\newcommand{\NumSynNoneMedian}{$-0.3\%$}

\newcommand{\NumSynNoneP}{$0.20$}

\newcommand{\NumSynP}{$1.0\times10^{-6}$}
\newcommand{\NumSynWins}{25}

\newcommand{\NumTauLosoMedianOne}{$+0.2\%$}
\newcommand{\NumTauLosoMedianTwo}{$+1.4\%$}

\newcommand{\NumTauLosoWorstTwo}{$+37.0\%$}

\newcommand{\NumTransChronoMedian}{0.93}

\newcommand{\NumTransLosoLessDamped}{$98\%$}

\newcommand{\NumTransLosoMedian}{0.72}
\newcommand{\NumTransLosoOutside}{$20.1\%$}
\newcommand{\NumTransLosoOutsideWorst}{$32.2\%$}
\newcommand{\NumTransScaffold}{0.45}
\newcommand{\NumUdeGateRateChrono}{$94.3\%$}

\newcommand{\NumUdeGateRateLoso}{$94.5\%$}
\newcommand{\NumUdeGateRateLosoMin}{$88.8\%$}

\newcommand{\vect}[1]{\bm{#1}}
\newcommand{\mat}[1]{\mathbf{#1}}
\newcommand{\R}{\mathbb{R}}
\newcommand{\dt}{\Delta t}
\newcommand{\gtheta}{g_\theta}
\newcommand{\venc}{v_{\mathrm{enc}}}
\newcommand{\decay}{e^{-\dt/\tau}}
\newcommand{\CodeURL}{\url{https://github.com/vvrs/ekf-ude}}  %
\newcommand{\gatethreshold}{\NumGateThreshold}  %

\begin{document}

\title{When Does a Learned Residual Help\\a Physics-Based EKF? A Leak-Free Study on NCLT}

\makeatletter  %
\newcommand{\linebreakand}{\end{@IEEEauthorhalign}\hfill\mbox{}\par
  \mbox{}\hfill\begin{@IEEEauthorhalign}}
\makeatother
\author{%
\IEEEauthorblockN{Vishnu Rudrasamudram}
\IEEEauthorblockA{IEEE Member, USA\\
vishnu.rudrasamudram@gmail.com}
\and
\IEEEauthorblockN{Prathamesh Dinesh Joshi}
\IEEEauthorblockA{Vizuara AI Labs\\
prathamesh@vizuara.com}
\and
\IEEEauthorblockN{Raj Abhijit Dandekar}
\IEEEauthorblockA{Vizuara AI Labs\\
raj@vizuara.com}
\linebreakand
\IEEEauthorblockN{Rajat Dandekar}
\IEEEauthorblockA{Vizuara AI Labs\\
rajatdandekar@vizuara.com}
\and
\IEEEauthorblockN{Sreedath Panat}
\IEEEauthorblockA{Vizuara AI Labs\\
sreedath@vizuara.com}}

\maketitle

\begin{abstract}
A learned residual in a filter's process model is fitted offline to per-step
targets but used online, in closed loop, on the filter's own estimates. We
study when such a residual helps an Extended Kalman Filter (EKF): a small
neural network inside a universal differential equation (UDE) for a robot's
speed, evaluated on all \NumLosoN{} sessions of the NCLT dataset. Every fitted
component is fitted only on sessions other than the one it is scored on, in
leave-one-session-out (LOSO) and chronological-shift evaluations, and the
primary test is fixed before the reported runs. The UDE is worse than its own
physics model on all \NumLosoPrimaryLosses{} LOSO sessions (mean position RMSE
\NumLosoScaffoldMean\,m to \NumLosoUdeMean\,m; nominal exact Wilcoxon
$p = $~\NumLosoPrimaryP), although a synthetic positive control shows that the
same pipeline recovers a residual when one exists. Diagnoses point to two
contributing factors. Ground-truth oracles find little headroom in speed
(\NumHeadSpeedLoso) against \NumHeadHeadingLoso{} in heading, and the trained
residual weakens the physics model's damping, so the speed estimate drifts
into states where the network extrapolates. An out-of-distribution gate
brings the UDE back close to the physics model in LOSO evaluation, but it is
still worse on all \NumChronoGateVsScaffoldLosses{} later sessions.
\end{abstract}


\section{Introduction}
\label{sec:introduction}

Process-model errors can bias the predictions of an Extended Kalman Filter
(EKF) between observations~\cite{kalman1960,barshalom2001}. Real vehicles have effects the model
leaves out (actuator lag, slip, drag, sensor scale errors), and these matter
most when exteroceptive corrections such as GPS are sparse and the filter
dead-reckons on the model alone. A common remedy is to keep the physics and
learn what it misses: a learned model predicts a residual that is added to
the physics model's
prediction~\cite{rackauckas2020universal,brossard2019learning,elasri2022residual}.
Universal differential equations (UDEs) make this precise by placing the
learned term inside a known differential equation~\cite{rackauckas2020universal}.

Residual learning is attractive because the filter keeps its structure: the
Kalman gain, the measurement model and the covariance update stay as they are.
That same property makes it easy to over-trust. The network is fitted offline,
by regression on ground-truth targets, but it is used online, inside a
closed-loop filter that feeds it the filter's own estimates. A residual that
fits its targets well can still change the filter's dynamics. And the benefit
is easy to overstate if any part of the pipeline (the network, its input
scaling, a novelty detector, or the noise settings) has seen the session it
is scored on.

This paper is an empirical study of one such hybrid: a learned residual
acceleration in the speed equation of a planar EKF, evaluated on the NCLT
dataset~\cite{carlevaris2016nclt}.\footnote{An earlier, unpublished version
of this work reported that the residual improved localization on NCLT. Its
evaluation let training, noise tuning and scoring share a session and used a
marginally stable discretization; with both corrected
(Sections~\ref{sec:method}--\ref{sec:setup}), the improvement does not
survive.} We ask \emph{when the residual helps, when it hurts, and why}. The study and its failure analysis are the contribution;
an out-of-distribution (OOD) gate is evaluated as a mitigation, not as the
method.

\paragraph*{Contributions}
\begin{enumerate}
  \item A leak-free evaluation protocol for learned components in a filter.
    Every fitted component is fitted per fold on training sessions only, each
    scored result records the sessions each component saw, and the primary
    metric and test are fixed before the reported runs. It covers leave-one-session-out
    (LOSO) evaluation over \NumLosoN{} sessions and a fixed chronological-shift
    evaluation.
  \item The result under that protocol: the UDE is worse than the physics
    scaffold on every session ($p = $~\NumLosoPrimaryP{} in LOSO
    evaluation), while a synthetic positive control shows that the pipeline
    recovers an injected residual ($p = $~\NumSynP).
  \item A failure analysis. Ground-truth oracles estimate what a correction could win:
    \NumHeadSpeedLoso{} for speed against \NumHeadHeadingLoso{} for heading.
    The learned residual weakens the scaffold's damping on every fold. An
    ablation that trains on a filtered speed, closer to what the filter feeds
    the network, makes the regression worse, and no session condition we
    measured correlates with it.
  \item An evaluation of a Mahalanobis OOD gate as a mitigation: in LOSO
    evaluation it brings the UDE back close to the physics scaffold, with no
    significant difference (which is not equivalence); under the chronological
    shift it is slightly worse than the scaffold on all
    \NumChronoGateVsScaffoldLosses{} sessions. Its closure rates suggest that it
    closes mostly on states the residual itself created.
\end{enumerate}

\section{Related Work}
\label{sec:related_work}

\paragraph*{Hybrid physics--ML dynamics}
Neural ODEs~\cite{chen2018neuralode} learn continuous-time dynamics outright;
UDEs~\cite{rackauckas2020universal} embed learned components in a known
differential equation~\cite{kidger2021thesis}; in our model, the learned
component is an additive residual acceleration. Hamiltonian and
Lagrangian networks~\cite{greydanus2019hamiltonian,cranmer2020lagrangian,lutter2019deep}
encode mechanical structure in the architecture, while physics-informed
networks~\cite{raissi2019physics,karniadakis2021physics} penalize the residuals
of governing equations during training. Surveys of the wider field
include~\cite{willard2022integrating,karniadakis2021physics}. These methods are
mostly evaluated in simulation or system identification; we study a UDE
residual inside a recursive filter, where the network's input comes from the
filter's own estimate.

\paragraph*{Learned components in filters}
Several works learn the error model of a filter's proprioceptive inputs.
Brossard and Bonnabel learn wheel-odometry and IMU errors for an EKF with
Gaussian processes, on NCLT itself~\cite{brossard2019learning}, AI-IMU learns the noise parameters of an
invariant EKF for dead reckoning~\cite{brossard2020}, and gyroscope denoising
learns a correction to the angular rate before
integration~\cite{brossard2020denoising}. AirIMU learns IMU corrections with
their uncertainty~\cite{qiu2023airimu}, and neural compensators have been
added to invariant EKFs for legged robots~\cite{lee2025legged}. Neural EKFs
learn the process model end to end~\cite{liu2024neural}, and Backprop
KF~\cite{haarnoja2016backprop} and differentiable particle
filters~\cite{jonschkowski2018differentiable} train through the filter.
Tutorials and surveys cover AI-aided Kalman
filters~\cite{shlezinger2025ai,feng2023review}. Brossard and Bonnabel report
gains on NCLT with sessions held out in time (the first 19 for training, the
next four for validation, the last four for testing)~\cite{brossard2019learning}.
Their Gaussian process predicts the pose increment from a window of sensor
inputs alone, and their EKF propagates the heading with the fiber-optic
gyro. Our residual sits in the state equation and takes the filter's own
speed as an input, the feedback path our diagnoses implicate. Our residual is trained by
regression on ground-truth targets, not through the filter;
Section~\ref{sec:diagnosis} examines what that does to the filter.

\paragraph*{Learned filters and the KalmanNet comparison}
KalmanNet~\cite{revach2022kalmannet} and its
extensions~\cite{revach2022unsupervised,ni2022rtsnet} replace the Kalman gain
with a recurrent network, which changes the update step instead of the
process model. KalmanNet's own NCLT experiment uses a single
session~\cite{revach2022kalmannet}; Song et al.\ apply it to wheel-odometry and
GPS fusion on all of NCLT and release a trained checkpoint~\cite{song2024practical}.
A comparison belongs in this study, but a fair one is not possible with that
checkpoint: the repository's default preprocessing builds its training files
from 22 of the 27 NCLT sessions, with 2 more for validation and 3 for
testing, so it would be scored mostly on data it was fitted on, and it uses
NCLT's consumer-grade GPS while we use the RTK GPS stream.\footnote{The split
is in \texttt{data/NCLT/preprocess.py}; the checkpoint and its configuration
are in \texttt{weights/kalman560/}; and
\texttt{configs/nclt/fusion/wheel\_gpsfusion\_split.py} reads the GPS files
without the \texttt{\_rtk} suffix; all in
\url{https://github.com/SongJgit/KalmanNet4SensorFusion}, commit
\texttt{87acdbc}.} A comparison with
KalmanNet retrained under our protocol is planned for a later version.

\paragraph*{Evaluation practice}
Distribution shift degrades learned models in ways in-distribution tests do
not reveal~\cite{ovadia2019}. We follow the standard remedy of scoring on
sessions no fitted component has seen, and we fix a single primary test
before the reported runs.

\section{Method}
\label{sec:method}

\subsection{Filter}
\label{sec:filter}

The EKF estimates the planar state
$\vect{x} = [p_x,\, p_y,\, \psi,\, v]^\top$: position, heading and forward
speed. Its inputs at each step are the mean wheel-encoder speed $\venc$ and
the yaw rate $\omega$ of NCLT's IMU (\texttt{ms25.csv}); we do not use the
dataset's fiber-optic gyro (\texttt{kvh.csv}), and the state has no gyro-bias
term. Its measurement is a GPS position fix
$\vect{z} = [p_x,\, p_y]^\top + \vect{\nu}$, $\vect{\nu} \sim
\mathcal{N}(\vect{0}, \mat{R})$, so $\mat{H} = [\mat{I}_2\;\, \mat{0}]$. The
filter runs at a fixed step $\dt = 0.1$\,s and applies a correction, in
Joseph form~\cite{bucy1968filtering}, at each step where a new fix arrives.
The prediction is
$\vect{x}^- = f(\vect{x}^+, \vect{u})$ and
$\mat{P}^- = \mat{F}\mat{P}^+\mat{F}^\top + \mat{Q}\,\dt$, where
$\mat{F} = \partial f/\partial\vect{x}$ and $\mat{Q}$ is a process-noise
intensity per second, so that noise settings mean the same at any rate. The
filter starts at the ground-truth pose with $v = 0$ and
$\mat{P}_0 = \mathrm{diag}(1, 1, 0.01, 1)$.

The physics scaffold and the UDE share the position and heading prediction,
\begin{equation}
  \begin{gathered}
  p_x^+ = p_x + v\cos\psi\,\dt,\qquad
  p_y^+ = p_y + v\sin\psi\,\dt,\\
  \psi^+ = \psi + \omega\,\dt,
  \end{gathered}
  \label{eq:kinematics}
\end{equation}
and differ only in how they predict the speed.

\subsection{Baseline, physics scaffold and UDE}
\label{sec:models}

The \emph{Baseline} sets $v^+ = \venc$ and uses $\venc$ in place of $v$
in~\eqref{eq:kinematics}: it integrates the wheel speed with no velocity
dynamics. We report it for context only.

The \emph{physics scaffold} treats speed as a state that lags the wheel speed
with time constant $\tau$. The \emph{UDE} adds a learned residual
acceleration $\gtheta(\vect{h})$ to that lag:
\begin{equation}
  \dot v = -\frac{v - \venc}{\tau} + \gtheta(\vect{h}),
  \label{eq:ude}
\end{equation}
where $\vect{h} \in \R^{12}$ is the feature vector of
Table~\ref{tab:features}. With $\gtheta = 0$ it is the physics scaffold.
Holding $\venc$ and $\gtheta$ constant over a step (zero-order hold), the
exact solution of~\eqref{eq:ude} is
\begin{equation}
  v^+ = \venc + (v - \venc)\,\decay + \gtheta\,\tau\bigl(1 - \decay\bigr),
  \label{eq:zoh}
\end{equation}
and the velocity row of the Jacobian is
\begin{equation}
  \frac{\partial v^+}{\partial v} = \decay
    + \tau\bigl(1 - \decay\bigr)\frac{\partial \gtheta}{\partial v}.
  \label{eq:fvv}
\end{equation}
Without the residual this factor lies in $(0, 1)$ for every $\dt/\tau$:
the scalar speed-lag transition is contractive for every positive step size. The other rows of $\mat{F}$ are analytic.
The speed $v$ enters the network through three features ($v$, $\venc - v$
and $|\venc - v|$), and $\partial\gtheta/\partial v$ is the one scalar
computed by automatic differentiation; every other feature is a function of
the sensor inputs alone. The model is discretized the same way everywhere it
is used: in the filter, in the training targets and in the synthetic
sessions.

\begin{table}[t]
\caption{Residual-network features $\vect{h} \in \R^{12}$. All are causal in the
inputs: differences are backward and rolling means trail. $v$ is the
ground-truth speed in training, smoothed over a centred window
(Section~\ref{sec:network}), and the filter's estimate in filtering.}
\label{tab:features}
\centering
\small
\begin{tabular}{@{}cll@{}}
\toprule
\# & Feature & Definition \\
\midrule
1  & $v$                    & speed (state) \\
2  & $\venc$                & mean wheel-encoder speed \\
3  & $a_x$                  & IMU forward acceleration \\
4  & $\omega$               & IMU yaw rate \\
5  & $|\omega|$             & turn magnitude \\
6  & $\venc\,\omega$        & speed--turn coupling \\
7  & $\dot v_{\mathrm{enc}}$ & backward difference of $\venc$ \\
8  & $\venc - v$            & tracking error \\
9  & $\bar v_{\mathrm{enc}}$ & 3-sample trailing mean of $\venc$ \\
10 & $\bar\omega$           & 3-sample trailing mean of $\omega$ \\
11 & $|\venc - v|$          & absolute tracking error \\
12 & $\dot\psi_{\mathrm{imu}}$ & backward difference of IMU heading \\
\bottomrule
\end{tabular}
\end{table}

\subsection{Residual network and training targets}
\label{sec:network}

The residual $\gtheta$ is a multilayer perceptron with two hidden layers of
64 ReLU units ($12 \to 64 \to 64 \to 1$; 5{,}057 parameters), applied to
features standardized with statistics from the sessions it is fitted on. Its output
is an acceleration in m/s$^2$.

Training targets invert~\eqref{eq:zoh}. Ground-truth speed $v^\star$ is
computed from NCLT's ground-truth positions by central differences and a
Savitzky--Golay filter~\cite{savitzky1964} (window 51 samples, order 2). The
target for the step from $k-1$ to $k$ is the residual that carries
$v^\star_{k-1}$ to $v^\star_k$ exactly:
\begin{equation}
  g^\star_k = \frac{v^\star_k - v_{\mathrm{enc},k}
    - (v^\star_{k-1} - v_{\mathrm{enc},k})\,\decay}{\tau\bigl(1 - \decay\bigr)},
  \label{eq:target}
\end{equation}
with the features built from $v^\star_{k-1}$ and the step's inputs, so
training uses ground-truth speed where the filter uses its own estimate.
Each session's targets are clipped to $\pm 3\sigma$ about zero, with $\sigma$
the standard deviation of that session's targets. The network is trained with Adam
\cite{kingma2015adam} (learning rate $10^{-3}$, batch 256, at most 200
epochs, learning rate halved when 15 epochs pass without a new best) on mean
squared error. Whole sessions are held out from the training sessions for
early stopping: about 15\% of them, at least two, drawn with the fold's
seed. The network and its scaler are fitted on the remaining sessions,
training stops after 30 epochs without a new best on the held-out sessions,
and the best epoch's weights are kept.

\subsection{Numerical fallback and OOD gate}
\label{sec:gate}

If the residual or its derivative is not finite, the \emph{numerical
fallback} uses the physics scaffold for that step. The \emph{OOD gate} does
the same when the step's features are far from those the physics scaffold
produces on the training sessions.
It measures the squared Mahalanobis distance~\cite{mahalanobis1936}
$d^2$ of the features from their training mean, using 11 of
the 12 features ($\venc - v$ is dropped because it is an exact linear
combination of two others) and a Ledoit--Wolf shrinkage
covariance~\cite{ledoit2004} of the features standardized by the detector's
own mean and standard deviation. The detector is fitted on features the physics
scaffold produces on the training sessions, with its own filtered speed. The
gate closes, setting $\gtheta = 0$ and $\partial\gtheta/\partial v = 0$,
when $d^2$ exceeds the 99th percentile of $\chi^2_{11}$, $\gatethreshold$; the
threshold was fixed before the reported runs.

Figure~\ref{fig:architecture} and Algorithm~\ref{alg:ekf_ude} summarize one step.

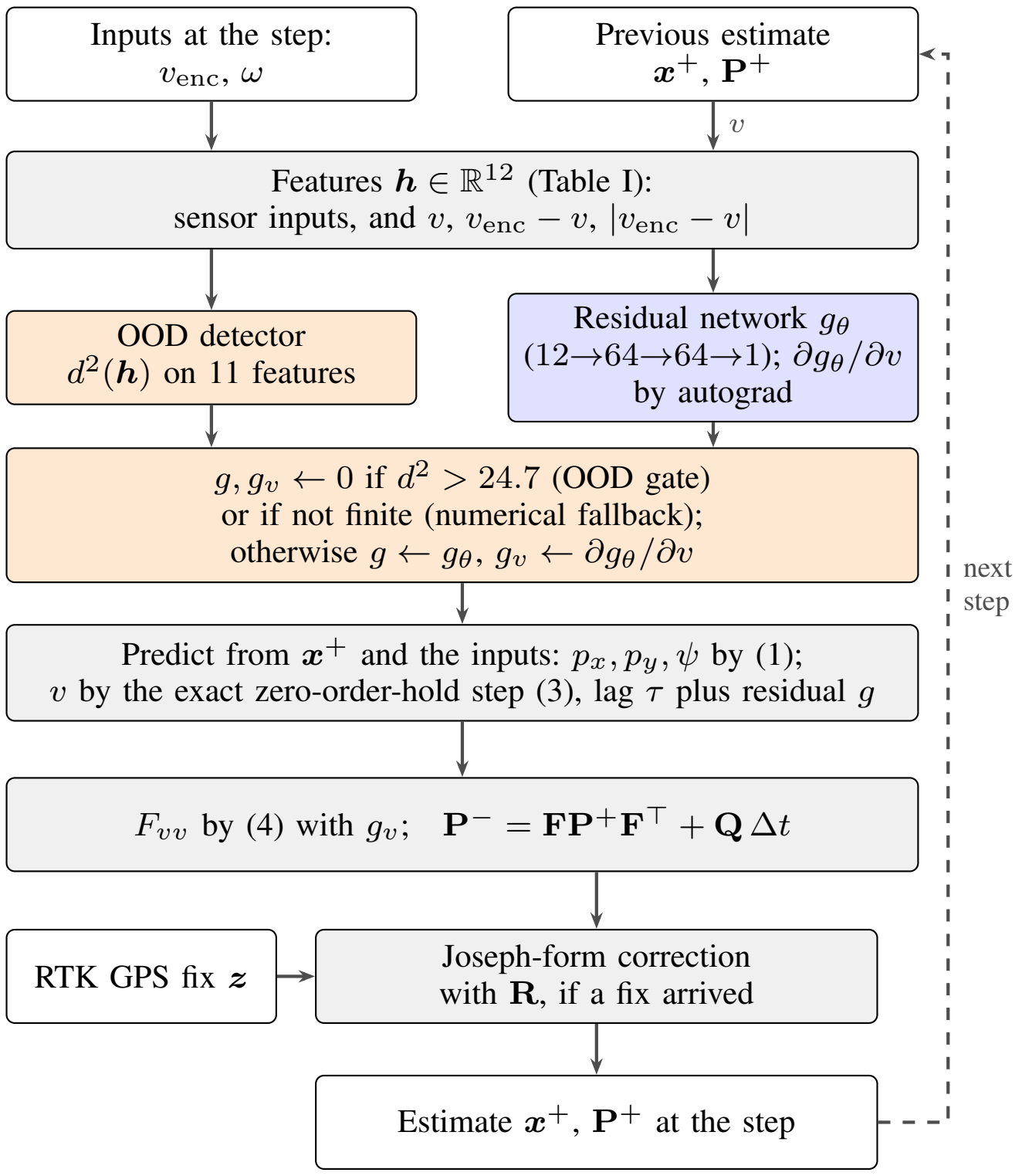
\begin{figure}[t]
\centering
\begin{tikzpicture}[
    font=\footnotesize, >={Stealth[length=4pt]},
    box/.style={draw, rounded corners=2pt, align=flush center, inner sep=3pt,
                minimum height=0.8cm},
    phys/.style={box, fill=black!6},
    learn/.style={box, fill=blue!12},
    gate/.style={box, fill=orange!18},
    io/.style={box, fill=white},
    arr/.style={->, thick, black!70}]
  \node[io,   text width=3.3cm] (in)   at (-2.15, 0)    {Inputs at the step:\\ $\venc$, $\omega$};
  \node[io,   text width=3.3cm] (st)   at ( 2.15, 0)    {Previous estimate\\ $\vect{x}^+$, $\mat{P}^+$};
  \node[phys, text width=7.6cm] (feat) at (0, -1.25)    {Features $\vect{h} \in \R^{12}$ (Table~\ref{tab:features}):\\
                                                         sensor inputs, and $v$, $\venc - v$, $|\venc - v|$};
  \node[gate, text width=3.3cm] (det)  at (-2.15, -2.6) {OOD detector\\ $d^2(\vect{h})$ on 11 features};
  \node[learn,text width=3.3cm] (mlp)  at ( 2.15, -2.6) {Residual network $\gtheta$\\ ($12{\to}64{\to}64{\to}1$);
                                                         $\partial\gtheta/\partial v$ by autograd};
  \node[gate, text width=7.6cm] (sel)  at (0, -3.95)    {$g, g_v \gets 0$ if $d^2 > \gatethreshold$ (OOD gate)\\
                                                         or if not finite (numerical fallback);\\
                                                         otherwise $g \gets \gtheta$, $g_v \gets \partial\gtheta/\partial v$};
  \node[phys, text width=7.6cm] (pred) at (0, -5.3)     {Predict from $\vect{x}^+$ and the inputs: $p_x, p_y, \psi$
                                                         by~\eqref{eq:kinematics};\\ $v$ by the exact
                                                         zero-order-hold step~\eqref{eq:zoh}, lag $\tau$ plus residual $g$};
  \node[phys, text width=7.6cm] (cov)  at (0, -6.6)     {$F_{vv}$ by~\eqref{eq:fvv} with $g_v$;\quad
                                                         $\mat{P}^- = \mat{F}\mat{P}^+\mat{F}^\top + \mat{Q}\,\dt$};
  \node[io,   text width=2.1cm] (gps)  at (-2.75, -7.9) {RTK GPS fix $\vect{z}$};
  \node[phys, text width=4.6cm] (cor)  at ( 1.15, -7.9) {Joseph-form correction\\ with $\mat{R}$, if a fix arrived};
  \node[io,   text width=4.6cm] (out)  at ( 1.15, -9.15){Estimate $\vect{x}^+$, $\mat{P}^+$ at the step};

  \draw[arr] (in.south)  -- (in.south |- feat.north);
  \draw[arr] (st.south)  -- node[right, font=\scriptsize] {$v$} (st.south |- feat.north);
  \draw[arr] (det.north |- feat.south) -- (det.north);
  \draw[arr] (mlp.north |- feat.south) -- (mlp.north);
  \draw[arr] (det.south) -- (det.south |- sel.north);
  \draw[arr] (mlp.south) -- (mlp.south |- sel.north);
  \draw[arr] (sel.south) -- (pred.north);
  \draw[arr] (pred.south) -- (cov.north);
  \draw[arr] (cor.north |- cov.south) -- (cor.north);
  \draw[arr] (gps.east) -- (cor.west);
  \draw[arr] (cor.south) -- (out.north);
  \draw[arr, dashed] (out.east) -- ++(0.6, 0) |- node[pos=0.25, right, font=\scriptsize, align=left]
        {next\\ step} (st.east);
\end{tikzpicture}
\caption{One filter step of the UDE with OOD gate, at $\dt = 0.1$\,s
(Algorithm~\ref{alg:ekf_ude}). Grey: the physics scaffold, which is this step
with $g = g_v = 0$; blue: the learned residual; orange: the OOD gate and the
numerical fallback. The fold supplies $\tau$, $\mat{Q}$, $\mat{R}$, the network, its
scaler and the detector (Fig.~\ref{fig:protocol}).}
\label{fig:architecture}
\end{figure}

\begin{algorithm}[t]
\caption{One filter step with the UDE and OOD gate}
\label{alg:ekf_ude}
\begin{algorithmic}[1]
\REQUIRE $\vect{x}^+, \mat{P}^+$; inputs $\venc, \omega$ and features
  $\vect{h}$; fold's $\tau, \mat{Q}, \mat{R}$; $\gtheta$, scaler, detector
\STATE $d^2 \gets$ Mahalanobis distance of $\vect{h}$ (11 features)
\IF{$d^2 > \gatethreshold$}
  \STATE $g \gets 0$;\; $g_v \gets 0$ \hfill (OOD gate closed)
\ELSE
  \STATE $g \gets \gtheta(\vect{h})$;\; $g_v \gets \partial\gtheta/\partial v$ \hfill (autograd)
  \IF{$g$ or $g_v$ not finite}
    \STATE $g \gets 0$;\; $g_v \gets 0$ \hfill (numerical fallback)
  \ENDIF
\ENDIF
\STATE Predict $p_x, p_y, \psi$ by~\eqref{eq:kinematics} and $v$ by~\eqref{eq:zoh}
\STATE $\mat{F} \gets$ analytic rows; $F_{vv} \gets \decay + \tau(1 - \decay)\,g_v$
\STATE $\mat{P}^- \gets \mat{F}\mat{P}^+\mat{F}^\top + \mat{Q}\,\dt$
\IF{a new GPS fix $\vect{z}$ arrived}
  \STATE Joseph-form correction of $\vect{x}^-, \mat{P}^-$ with $\vect{z}, \mat{R}$
\ENDIF
\end{algorithmic}
\end{algorithm}

\section{Experimental Setup}
\label{sec:setup}

\subsection{Data}
\label{sec:data}

NCLT~\cite{carlevaris2016nclt} contains 27 sessions of a Segway robot on the
University of Michigan North Campus, recorded from January 2012 to April 2013.
We use all 27. They are, in 2012,
01-08, 01-15, 01-22, 02-02, 02-04, 02-05, 02-12, 02-18, 02-19, 03-17, 03-25,
03-31, 04-29, 05-11, 05-26, 06-15, 08-04, 08-20, 09-28, 10-28, 11-04, 11-16,
11-17 and 12-01, and in 2013, 01-10, 02-23 and 04-05. Each session is
synchronized to a single $10$\,Hz rate, which the targets, the network and the
filter all share. The GPS measurements are NCLT's RTK GPS stream. Its file logs each position
solution as two or three rows with the same position, which we count as one
fix; we keep the fixes of fix mode 3 or better that fall inside a bounding box
around the campus, and the filter applies a correction whenever a fix arrives. Errors are
measured against NCLT's ground-truth poses, a SLAM solution over all sessions
built with lidar scan matching and the RTK GPS, with odometry interpolating
between graph nodes~\cite{carlevaris2016nclt}; six ground-truth files open with up
to 0.9\,s of missing poses, which we drop.

\subsection{Protocols}
\label{sec:protocols}

\paragraph*{LOSO evaluation}
Each of the \NumLosoN{} sessions is scored once, by components fitted on the
other \NumLosoTrainN{}. This gives \NumLosoN{} folds and \NumLosoN{} paired
scores per model. It is the headline
evaluation.

\paragraph*{Chronological-shift evaluation}
One fold, fixed before the reported runs: the components are fitted on the \NumChronoTrainN{}
sessions from January to June 2012 (01-08 through 06-15) and scored on the
\NumChronoN{} from
August 2012 to April 2013. It measures behaviour as conditions drift after
deployment. Earlier runs of the protocol used 21 sessions, the ones we then
believed had wheel data, with training through May 2012; when we found that
the other six have it too, we extended both protocols to all 27 before the
reported runs. It is not a seasonal comparison: NCLT's condition labels record
snow on only \NumSnowSessions{} of the \NumLosoN{} sessions.

\subsection{What each fold fits}
\label{sec:fitting}

Every fitted component sees only the fold's training sessions
(Fig.~\ref{fig:protocol}).

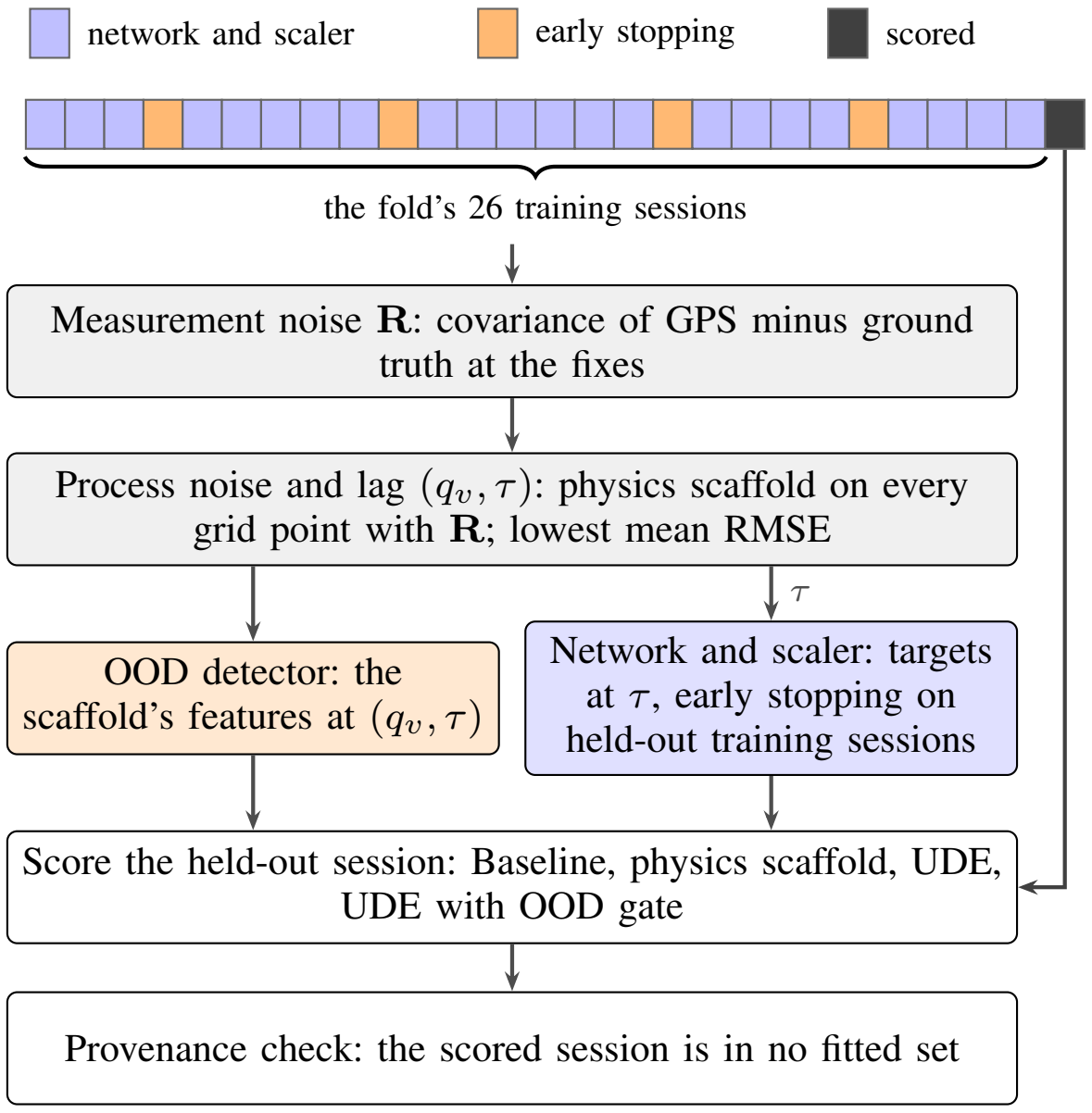
\begin{figure}[t]
\centering
\begin{tikzpicture}[
    font=\footnotesize, >={Stealth[length=4pt]},
    box/.style={draw, rounded corners=2pt, align=flush center, inner sep=3pt,
                minimum height=0.8cm},
    phys/.style={box, fill=black!6},
    learn/.style={box, fill=blue!12},
    gate/.style={box, fill=orange!18},
    io/.style={box, fill=white},
    arr/.style={->, thick, black!70},
    cell/.style={draw=black!60, minimum width=0.28cm, minimum height=0.35cm,
                 inner sep=0pt, anchor=west},
    net/.style={cell, fill=blue!25},
    es/.style={cell, fill=orange!55},
    scored/.style={cell, fill=black!75}]
  \node[net,    label={[font=\scriptsize]east:network and scaler}] at (-3.75, 0.65) {};
  \node[es,     label={[font=\scriptsize]east:early stopping}]     at (-0.55, 0.65) {};
  \node[scored, label={[font=\scriptsize]east:scored}]             at ( 1.95, 0.65) {};
  \foreach \i in {1,...,27} {
    \pgfmathsetmacro{\x}{-3.78 + (\i - 1) * 0.28}
    \ifnum\i=27 \node[scored] (s\i) at (\x, 0) {};
    \else\ifnum\i=4 \node[es] (s\i) at (\x, 0) {};
    \else\ifnum\i=10 \node[es] (s\i) at (\x, 0) {};
    \else\ifnum\i=17 \node[es] (s\i) at (\x, 0) {};
    \else\ifnum\i=22 \node[es] (s\i) at (\x, 0) {};
    \else \node[net] (s\i) at (\x, 0) {};
    \fi\fi\fi\fi\fi
  }
  \draw[decorate, decoration={brace, mirror, amplitude=4pt}, thick]
    (s1.south west) ++(0, -0.05) -- ($(s26.south east) + (0, -0.05)$)
    node[midway, below=4pt, font=\scriptsize] (trainlbl)
    {the fold's \NumLosoTrainN{} training sessions};

  \node[phys,  text width=7.0cm] (R)    at (-0.3, -1.55) {Measurement noise $\mat{R}$: covariance of GPS minus
                                                          ground truth at the fixes};
  \node[phys,  text width=7.0cm] (grid) at (-0.3, -2.75) {Process noise and lag $(q_v, \tau)$: physics scaffold
                                                          on every grid point with $\mat{R}$; lowest mean RMSE};
  \node[gate,  text width=3.3cm] (det)  at (-2.15, -4.1) {OOD detector: the scaffold's features at $(q_v, \tau)$};
  \node[learn, text width=3.3cm] (nn)   at ( 1.55, -4.1) {Network and scaler: targets at $\tau$, early stopping
                                                          on held-out training sessions};
  \node[io,    text width=7.0cm] (score)at (-0.3, -5.45) {Score the held-out session: Baseline, physics scaffold,
                                                          UDE, UDE with OOD gate};
  \node[io,    text width=7.0cm] (check)at (-0.3, -6.6)  {Provenance check: the scored session is in no fitted set};

  \draw[arr] (trainlbl.south -| R.north) -- (R.north);
  \draw[arr] (R.south) -- (grid.north);
  \draw[arr] (det.north |- grid.south) -- (det.north);
  \draw[arr] (nn.north |- grid.south) -- node[right, font=\scriptsize] {$\tau$} (nn.north);
  \draw[arr] (det.south) -- (det.south |- score.north);
  \draw[arr] (nn.south) -- (nn.south |- score.north);
  \draw[arr] (score.south) -- (check.north);
  \draw[arr, black!75] (s27.south) -- (s27.south |- score.east) -- (score.east);
\end{tikzpicture}
\caption{What one LOSO fold fits, and on which sessions (illustrative strip).
Every component is fitted on the fold's training sessions only; the network
and its scaler use them less the early-stopping sessions (about 15\%, at least
two). The held-out session is used only for scoring. The chronological-shift
evaluation is one such fold, fitted on the \NumChronoTrainN{} sessions from
January to June 2012 and scored on the \NumChronoN{} later ones.}
\label{fig:protocol}
\end{figure}

\begin{itemize}
  \item \textbf{Measurement noise} $\mat{R}$: the covariance of GPS minus
    ground truth at new fixes, pooled over the training sessions.
  \item \textbf{Process noise and lag}: $\mat{Q} = \mathrm{diag}(1, 1,
    0.001, q_v)$ per second, with $q_v \in \{10^{-3}, 10^{-2}, 10^{-1}, 1\}$
    and $\tau \in \{0.125, 0.25, 0.5, 1, 2\}$\,s from a grid fixed before the
    reported runs. The physics scaffold is run on each training session at each grid
    point with the fold's $\mat{R}$, and the fold takes the point with the
    lowest mean position RMSE. All models in the fold share it.
  \item \textbf{Residual network and scaler}: fitted on the training
    sessions' targets at the fold's $\tau$, less the early-stopping sessions
    drawn from them (Section~\ref{sec:network}).
  \item \textbf{OOD detector}: fitted on the physics scaffold's features over
    the training sessions, at the fold's $(q_v, \tau)$.
\end{itemize}
Each scored result records the sessions every component was fitted on, and
an automatic check confirms that the scored session is in none of them. Each
fold uses one recorded seed (seed 0). A saved configuration replays every
run exactly; the code, the configurations and the protocol decisions are at
\CodeURL.

\subsection{Models compared}
\label{sec:compared}

In every fold we score, with the same settings and on the same sessions: the
Baseline (context only), the physics scaffold, the UDE, and the UDE with OOD
gate.

\subsection{Metric and tests}
\label{sec:metric}

The \textbf{primary metric}, fixed before the reported runs, is the mean over scored
sessions of each session's position RMSE. The \textbf{primary test} is a
two-sided exact paired Wilcoxon signed-rank test~\cite{wilcoxon1945} of the
UDE against the physics scaffold over the LOSO sessions, because that
difference is the network's contribution. There is exactly one primary test.
The metric, the test, the $(q_v, \tau)$ grid and the gate threshold were fixed
before the reported 27-session runs, not before we had seen any result:
earlier runs on 21 sessions (Section~\ref{sec:protocols}) and the earlier
version of this work preceded them. The test's $p$-value is nominal. Two LOSO
folds share all but one of their training sessions, and the sessions repeat
routes on one campus, so the paired differences are not fully independent;
the count of sessions on which the UDE loses, and the mean difference,
describe the result directly.
A session's \textbf{residual gain} is the relative reduction in its position
RMSE from adding the residual to the physics scaffold; a negative residual
gain is a regression. Secondary results are the median residual gain, the win
rate, the worst-case regression, and the UDE with OOD gate against the
physics scaffold and against the UDE. Baseline-relative numbers are context
only.

A filter whose state or covariance stops being finite has diverged. It is
scored rather than dropped: its RMSE is infinite, so it loses every
comparison and its model's mean RMSE is infinite. We then also give the mean
over finished sessions, labelled as such. If the reference diverges the
session counts as a win for the candidate, and if both diverge it is a tie.

\subsection{Positive control and diagnoses}
\label{sec:diagnoses}

\paragraph*{Synthetic positive control}
To check that the pipeline can find a residual when one exists, we run LOSO
evaluation on \NumSynN{} synthetic sessions of 30\,s each. The true speed follows
\eqref{eq:ude}, stepped with~\eqref{eq:zoh}, with $\tau = 0.5$\,s and an
injected residual inside the network's model class, $g = -3|\omega| +
(\venc - v)$ (braking in turns and faster tracking of the wheel speed). Wheel,
IMU and 1\,Hz GPS streams are generated with noise. A second control injects
no residual, so the UDE should do no harm.

\paragraph*{Diagnoses}
These vary a fold while keeping its sessions and settings; they are reported
as diagnostics, not as tests.
\begin{itemize}
  \item \textbf{Speed headroom}: the physics scaffold with its speed
    prediction replaced by the smoothed ground-truth speed $v^\star$. Its gain
    over the scaffold is an oracle estimate of what a speed correction could
    win, not a bound: $v^\star$ is smoothed over a centred 5.1\,s window
    (Section~\ref{sec:network}), so this oracle sees the future and is not
    exact.
  \item \textbf{Filter-speed ablation}: the network is trained on features
    built from the physics scaffold's filtered speed on the training sessions
    instead of $v^\star$, partially reducing the mismatch between training
    and filtering inputs. The targets stay those of~\eqref{eq:target}, from the
    ground-truth speed.
  \item \textbf{Gate without gating}: the rate at which the OOD gate would
    close, and the mean Mahalanobis distance, on the physics scaffold's own
    speed and on the UDE's own speed, neither of which is gated. The scaffold's
    rate separates closures caused by the data from closures caused by the
    residual.
  \item \textbf{GPS outages}: the speed headroom with GPS withheld for
    $L \in \{30, 60, 120\}$\,s after every 60\,s of GPS, where dead reckoning
    matters more. The outages apply to every session of the fold, so
    $\mathbf{R}$, $(q_v, \tau)$ and the detector are fitted under them too.
  \item \textbf{Heading headroom}: the same oracle for the other channel, the
    physics scaffold with its heading prediction replaced by the ground-truth
    heading, with and without GPS outages. Its gain estimates what a correction
    of the yaw rate could win.
\end{itemize}

\section{Results}
\label{sec:results}

\subsection{Primary result: LOSO evaluation}
\label{sec:primary}

The UDE is worse than the physics scaffold on all \NumLosoPrimaryLosses{} of
the \NumLosoN{} sessions. The primary metric, mean per-session
position RMSE, rises from \NumLosoScaffoldMean\,m to \NumLosoUdeMean\,m, and
the exact two-sided Wilcoxon test gives $p = $~\NumLosoPrimaryP{}, the
smallest value possible with \NumLosoN{} pairs (Table~\ref{tab:main_results});
it is nominal, because the folds share training sessions
(Section~\ref{sec:metric}). The
median residual gain is \NumLosoPrimaryMedian{}, and the worst regression is
\NumLosoPrimaryWorst{} (session \NumLosoPrimaryWorstSession). Every fold's
components are fitted on the other \NumLosoTrainN{} sessions (the network on
those less its early-stopping sessions), spread over the whole 15
months, so the regression is not an artefact of the chronological split. The UDE with OOD gate comes back close to the
physics scaffold: it beats the UDE on all \NumLosoGateVsUdeWins{} sessions (median
residual gain over the UDE \NumLosoGateVsUdeMedian) and does not differ
significantly from the physics scaffold ($p = $~\NumLosoGateVsScaffoldP{}; mean
\NumLosoGateMean\,m against \NumLosoScaffoldMean\,m, median
\NumLosoGateVsScaffoldMedian{}, worst \NumLosoGateVsScaffoldWorst). No
significant difference is not evidence of equivalence.

As context, all \NumLosoTauFolds{} folds selected the same grid point,
$(q_v, \tau) = (\NumLosoQv, \NumLosoTau\,\mathrm{s})$, the lower corner of the
grid. The physics scaffold is then practically the Baseline (median
difference \NumLosoScaffoldVsBaselineMedian, $p = $~\NumLosoScaffoldVsBaselineP,
worst \NumLosoScaffoldVsBaselineWorst): on NCLT, the lag model adds nothing
over integrating the wheel speed.

\begin{table}[t]
\caption{Position RMSE per session (m): mean (the primary
metric) and median over the scored sessions.}
\label{tab:main_results}
\centering
\footnotesize
\setlength{\tabcolsep}{4pt}
\begin{tabular}{@{}lcccc@{}}
\toprule
 & \multicolumn{2}{c}{LOSO ($n = \NumLosoN$)} & \multicolumn{2}{c}{Chrono.\ shift ($n = \NumChronoN$)} \\
\cmidrule(lr){2-3}\cmidrule(lr){4-5}
Model & Mean & Median & Mean & Median \\
\midrule
Baseline (context) & 7.89 & 7.23 & 9.80 & 7.41 \\
Physics scaffold & 7.90 & 7.33 & 9.80 & 7.41 \\
UDE & 12.20 & 10.58 & 17.55 & 15.64 \\
UDE with OOD gate & 7.93 & 7.33 & 9.95 & 7.51 \\
\bottomrule

\end{tabular}
\end{table}

\begin{figure}[t]
  \centering
  \includegraphics[width=\columnwidth]{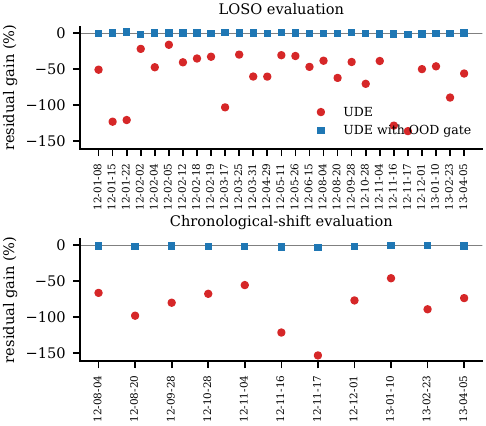}
  \caption{Residual gain per session: the relative change in position RMSE
  from adding the residual to the physics scaffold (negative is a regression),
  for the UDE and the UDE with OOD gate, in LOSO evaluation (top) and under the
  chronological shift (bottom). Sessions are labelled YY-MM-DD.}
  \label{fig:per_session}
\end{figure}

\subsection{Chronological shift and the OOD gate}
\label{sec:shift}

Under the chronological shift the UDE is again worse on all
\NumChronoPrimaryLosses{} scored sessions (mean \NumChronoScaffoldMean\,m to
\NumChronoUdeMean\,m, $p = $~\NumChronoPrimaryP, median
\NumChronoPrimaryMedian, worst \NumChronoPrimaryWorst{} on
\NumChronoPrimaryWorstSession). The UDE with OOD gate is close to the physics
scaffold but consistently slightly worse: median \NumChronoGateVsScaffoldMedian,
better on \NumChronoGateVsScaffoldWins{} of \NumChronoN{} sessions
($p = $~\NumChronoGateVsScaffoldP).

The gate closes on a median of \NumLosoGateRate{} of steps in LOSO evaluation
(range \NumLosoGateRateMin--\NumLosoGateRateMax) and \NumChronoGateRate{}
under the chronological shift. Applied to the physics scaffold's own speed,
the same detectors close on only \NumScaffoldGateRateLoso{} and
\NumScaffoldGateRateChrono{} of steps; applied to the UDE's own, ungated
speed, they would close on \NumUdeGateRateLoso{} and \NumUdeGateRateChrono{}
(at least \NumUdeGateRateLosoMin{} on every LOSO session). This suggests that most
closures are caused by the residual moving the filter's speed out of the
training distribution, not by novel conditions in the data: the gate mainly
limits damage the UDE does to itself.

\subsection{Synthetic positive control}
\label{sec:positive_control}

The pipeline does find a residual when one exists. On synthetic sessions with
the injected residual, the UDE beats the physics scaffold on \NumSynWins{} of
\NumSynN{} sessions (median residual gain \NumSynMedian, $p = $~\NumSynP). With no
injected residual it has no significant effect (median \NumSynNoneMedian,
$p = $~\NumSynNoneP). The control uses the same discretization, features,
training and protocol as the real-data results.

\subsection{Diagnoses}
\label{sec:diagnosis}

\paragraph*{Headroom}
Even the smoothed ground-truth speed would help little on NCLT. Replacing the
physics scaffold's speed with it reduces position RMSE by
a median of \NumHeadSpeedLoso{} in LOSO evaluation ($p = $~\NumHeadSpeedLosoP)
and \NumHeadSpeedChrono{} under the chronological shift
(Table~\ref{tab:headroom}). The headroom shrinks when GPS is withheld, to
\NumHeadSpeedLosoLongest{} with \NumOutageLongest\,s outages, the opposite of
what dead reckoning would suggest. Heading carries the error instead:
replacing the heading with the ground truth reduces it by
\NumHeadHeadingLoso{} (LOSO, better on \NumHeadHeadingLosoWins{} of \NumLosoN, $p = $~\NumHeadHeadingLosoP)
and \NumHeadHeadingChrono{} (chronological shift), and still
\NumHeadHeadingLosoLongest{} with \NumOutageLongest\,s outages.

\begin{table}[t]
\caption{Headroom: median gain in position RMSE over the physics scaffold of
the physics scaffold with the ground-truth speed or the ground-truth heading,
with GPS withheld for the given time after every 60\,s.}
\label{tab:headroom}
\centering
\footnotesize
\setlength{\tabcolsep}{4pt}
\begin{tabular}{@{}lcccc@{}}
\toprule
 & \multicolumn{2}{c}{True speed} & \multicolumn{2}{c}{True heading} \\
\cmidrule(lr){2-3}\cmidrule(lr){4-5}
GPS outage & LOSO & Chrono. & LOSO & Chrono. \\
\midrule
None & $+3.8\%$ & $+5.6\%$ & $+33.7\%$ & $+49.9\%$ \\
30\,s & $+3.7\%$ & $+4.7\%$ & $+38.3\%$ & $+45.2\%$ \\
60\,s & $-0.1\%$ & $+3.7\%$ & $+32.2\%$ & $+45.6\%$ \\
120\,s & $+0.2\%$ & $+2.1\%$ & $+29.1\%$ & $+33.2\%$ \\
\bottomrule

\end{tabular}
\end{table}

\paragraph*{The residual weakens the damping}
Figure~\ref{fig:fvv} shows the velocity transition factor~\eqref{eq:fvv} at
each step of the UDE in LOSO evaluation. The physics scaffold's factor is
$e^{-\dt/\tau} = $~\NumTransScaffold{} at $\tau = \NumLosoTau$\,s. With the residual, the per-session
median is \NumTransLosoMedian{} (\NumTransChronoMedian{} under the
chronological shift); the residual makes the speed less damped than the
scaffold on \NumTransLosoLessDamped{} of steps, and on a median
\NumTransLosoOutside{} of steps (up to \NumTransLosoOutsideWorst) the factor
exceeds 1, so the step amplifies the speed error. The trained network has
learned $\partial\gtheta/\partial v > 0$, which weakens the lag that
damps the scaffold's speed (and nearly cancels it under the chronological
shift). The speed estimate then drifts into states the
network never saw in training, where it extrapolates: the ungated residual
averages \NumResLosoAbs\,m/s$^2$ in magnitude (median session; mean
\NumResLosoMean\,m/s$^2$), against \NumResLosoGateAbs\,m/s$^2$ on the steps
the OOD gate admits. Its sign flips under the chronological shift (mean
\NumResChronoMean\,m/s$^2$), and it falls with wheel speed (Spearman
\NumResLosoRhoSpeed) but not with turning (\NumResLosoRhoTurn).

\begin{figure}[t]
  \centering
  \includegraphics[width=\columnwidth]{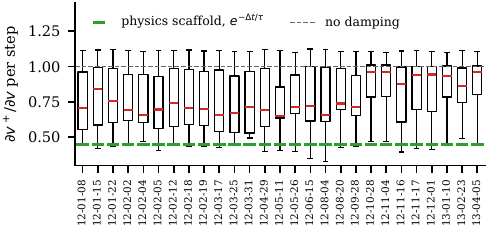}
  \caption{Velocity transition factor $\partial v^+/\partial v$ per step of
  the UDE, per session (LOSO evaluation; boxes: quartiles, whiskers: 1st and
  99th percentiles). Each session's physics-scaffold factor, at its fold's
  $\tau$, is marked in green; above the dashed line the step amplifies the
  speed error.}
  \label{fig:fvv}
\end{figure}

\paragraph*{Training on the filter's speed}
Narrowing the mismatch between training and filtering inputs does not help.
Retrained on features built from the physics scaffold's filtered speed, which
is closer to what the filter feeds the network than the ground truth, the UDE
is worse than the original UDE on \NumFsWorseThanUde{} of \NumFsN{} sessions.
On \NumFsBlowups{} of them its error grows beyond
$10^{\NumFsBlowupExponent}$\,m, so its median residual gain is itself a
blow-up, and the UDE with OOD gate diverges on \NumFsGateDiverged{} of the
\NumFsN{}.

\subsection{What predicts a regression}
\label{sec:covariates}

No session condition we measured correlates with the UDE's regression,
though with so few sessions these tests have little power. We computed
\NumCovTests{} Spearman correlations per protocol, of residual gain (UDE and
UDE with OOD gate) with minimum, maximum and mean temperature, snow, snow depth, foliage, calendar date,
ground-truth speed and its variability, and the Mahalanobis distance and gate
rate of the physics scaffold and of the UDE, each on its own, ungated, speed.
Over the session conditions, the UDE's gain has
$|\rho| \le$~\NumCovLosoUdeCondMaxRho{} and $p \ge$~\NumCovLosoUdeCondMinP{} in
LOSO evaluation, and $|\rho| \le$~\NumCovChronoUdeCondMaxRho{} and $p
\ge$~\NumCovChronoUdeCondMinP{} under the chronological shift.

No correlation of either gain, with a condition or a filter statistic,
survives a Bonferroni correction for one protocol's \NumCovTests{} tests
($p <$~\NumCovBonferroni): \NumCovLosoBelowBonferroni{} pass in LOSO evaluation
and \NumCovChronoBelowBonferroni{} under the chronological shift, whose
smallest $p$-values are \NumCovLosoMinP{} and \NumCovChronoMinP. The
strongest, which we report as exploratory only, are in LOSO evaluation the
gated UDE's gain with \NumCovLosoGateFilterTopName{} ($\rho =
$~\NumCovLosoGateFilterTopRho, $p = $~\NumCovLosoGateFilterTopP) and with
\NumCovLosoGateCondTopName{} ($\rho = $~\NumCovLosoGateCondTopRho, $p =
$~\NumCovLosoGateCondTopP), and the UDE's with
\NumCovLosoUdeFilterTopName{} ($\rho = $~\NumCovLosoUdeFilterTopRho, $p =
$~\NumCovLosoUdeFilterTopP); and the gated UDE's with
\NumCovChronoGateCondTopName{} ($\rho = $~\NumCovChronoGateCondTopRho, $p =
$~\NumCovChronoGateCondTopP) under the chronological shift. The UDE's
regression does not follow the conditions we measured; it is consistent with
what the residual does to the filter's dynamics.

The physics scaffold itself is insensitive to $\tau$ for most sessions: the
median session's RMSE changes by \NumTauLosoMedianOne{} at $\tau = 1$\,s and
\NumTauLosoMedianTwo{} at 2\,s relative to the chosen $\tau$, though a few
sessions are fragile (up to \NumTauLosoWorstTwo{} at 2\,s).

\section{Discussion}
\label{sec:discussion}

\paragraph*{What the results mean}
The diagnoses point to two contributing factors, neither of which needs a
shift in conditions. A drift may add to them: on the sessions the
chronological shift scores, the UDE's median residual gain is
\NumLosoPrimaryMedianOnChronoScored{} in LOSO evaluation but
\NumChronoPrimaryMedian{} when it is trained only on the earlier sessions,
although fewer training sessions could explain that too. First, the residual
corrects a channel with little to correct: on
NCLT, even the smoothed ground-truth speed reduces the error by only
\NumHeadSpeedLoso, and by less when GPS is withheld, while the
ground-truth heading reduces it by \NumHeadHeadingLoso. Second, the
residual is trained by regression on per-step targets and then used in closed
loop. Nothing in training penalizes a state-dependent residual that weakens
the physics scaffold's damping, and the trained networks show exactly that. In the
filter the speed estimate then drifts out of the training distribution and
the network extrapolates. The OOD gate interrupts this loop, which is consistent
with its bringing the UDE back close to the scaffold; but it does so by switching the residual
off on a median \NumLosoGateRate{} of steps, and what remains of the residual
adds nothing. The positive control makes a broken pipeline unlikely: when the residual
is inside the model class and has something to win, the same code finds it.

Two lessons carry beyond this system. Measure the headroom of each channel
with an oracle before learning a correction for it; here that test needs no
training and would have pointed to heading. And check the closed-loop
transition factor of a learned residual, not only its fit: a residual that
fits its targets can still remove the damping the physics provides.

\paragraph*{Limitations}
The residual is tied to this system. Its features are specific to a
wheeled robot with encoders and an IMU, and they would have to be redesigned
for another platform; the method is not a component that transfers without
that work. It also needs a physics model that is differentiable in the state,
here the first-order lag, both to discretize the UDE exactly and to
propagate the covariance through $\partial\gtheta/\partial v$. The network is
trained on features built from ground-truth speed but, in the filter, sees
the filter's own speed estimate, so its inputs differ between training and
use; our filter-speed ablation tests one way of partially reducing that difference.
The residual is fitted by regression on per-step targets, not through the
filter, so nothing in training penalizes a residual that changes the
filter's dynamics. The reference is not independent of the
inputs: NCLT's ground truth is a SLAM solution over all sessions that also
uses the RTK GPS, with odometry between its nodes. $\mat{R}$ is therefore the
covariance of the GPS against a reference partly built from it, and the
ground-truth speed may lean towards the wheel speed between nodes, which
would lower the speed headroom. Leak-free here means that no fitted component
saw its scored session; the reference is a joint solution, and the filter
starts at the scored session's ground-truth pose. The heading headroom may
partly reflect our use of the IMU's yaw rate without a bias state; the
fiber-optic gyro, which Brossard and Bonnabel propagate
with~\cite{brossard2019learning}, or a bias state, is a classical fix to try
before a learned one. Finally, the study uses one dataset, one platform, one
seed per fold and an oracle built from smoothed ground truth.

\paragraph*{Future work}
Three changes address the failure directly: training the residual through
the filter, so that its closed-loop effect is part of the loss; constraining
$\partial\gtheta/\partial v \le 0$, or removing the speed from its inputs, so
that it cannot cancel the damping; and moving the residual to the yaw rate,
where the heading oracle shows the headroom is. A comparison with KalmanNet
retrained under this protocol, and more sessions and platforms, would place
the result.

\section{Conclusion}
\label{sec:conclusion}

Under a leak-free protocol, a learned UDE residual in the speed equation of an
EKF makes localization on NCLT worse on every session, although the same
pipeline recovers a residual in a positive control. The residual corrects a
channel with almost no headroom and, trained by regression, weakens the
physics scaffold's damping; an OOD gate limits the damage but does not turn it
into a gain. Learned residuals in filters should be evaluated with leak-free
folds, an oracle headroom check per channel, and a check of the closed-loop
transition factor.

\section*{Acknowledgments}
Claude (Anthropic) was used for code development, data analysis, internal
reviews and citation checks, and manuscript drafting and editing. The authors
checked all results and references and take full responsibility for the
content.

\label{body-end}
\bibliographystyle{IEEEtran}
\bibliography{references}

\end{document}